\documentclass[10pt,twocolumn,letterpaper]{article}

\usepackage[pagenumbers]{cvpr}

\usepackage{multirow}
\usepackage{colortbl}
\usepackage{pifont}
\usepackage[accsupp]{axessibility}

\definecolor{findbg}{HTML}{EEF3F8}
\definecolor{findrule}{HTML}{2A5D8F}
\newcommand{\finding}[2]{\par\vspace{1pt}\noindent{\setlength{\fboxsep}{3pt}\colorbox{findbg}{\parbox{\dimexpr\linewidth-2\fboxsep\relax}{\small\textcolor{findrule}{\textbf{Finding #1.}} #2}}}\par\vspace{2pt}}

\definecolor{bestpink}{RGB}{253,231,238}
\definecolor{bestblue}{RGB}{28,78,170}

\newcommand{\thinhline}{\specialrule{0.3pt}{1.5pt}{1.5pt}}

\newlength{\logoh}
\newcommand{\logo}[1]{%
  \IfFileExists{logos/#1.pdf}{\raisebox{-0.17em}[0pt][0pt]{\includegraphics[height=\logoh]{logos/#1.pdf}}}{%
  \IfFileExists{logos/#1.png}{\raisebox{-0.17em}[0pt][0pt]{\includegraphics[height=\logoh]{logos/#1.png}}}{%
  \hspace*{\logoh}}}\hspace{0.35em}}
\definecolor{firstbg}{HTML}{E6DFF3}
\definecolor{secondbg}{HTML}{FBEFC9}
\newlength{\hlw}
\newcommand{\firstcell}[1]{{\setlength{\fboxsep}{1pt}\colorbox{firstbg}{\makebox[\hlw]{\textbf{\boldmath #1}}}}}
\newcommand{\secondcell}[1]{{\setlength{\fboxsep}{1pt}\colorbox{secondbg}{\makebox[\hlw]{#1}}}}

\definecolor{cvprblue}{rgb}{0.21,0.49,0.74}
\usepackage[breaklinks,colorlinks,allcolors=cvprblue]{hyperref}

\def\confName{CVPR}
\def\confYear{2027}

\title{SpecuSpace: A Controlled Benchmark for \\ Spatial Reasoning with Mirror Reflections}

\author{Qingzheng Xu$^{1}$ \quad Chen Liu$^{2}$ \quad Ru Cao$^{1}$ \quad Tianqing Zhu$^{3}$ \quad Ling Chen$^{2}$ \quad Xin Yu$^{4}$\\[0.4em]
$^{1}$The University of Queensland \quad $^{2}$University of Technology Sydney\\
$^{3}$City University of Macau \quad $^{4}$University of Adelaide
}

\begin{document}
\twocolumn[{%
  \renewcommand\twocolumn[1][]{#1}%
  \maketitle
  \vspace{-2em}
  \begin{center}
    \captionsetup{type=figure}
    \includegraphics[width=0.95\textwidth]{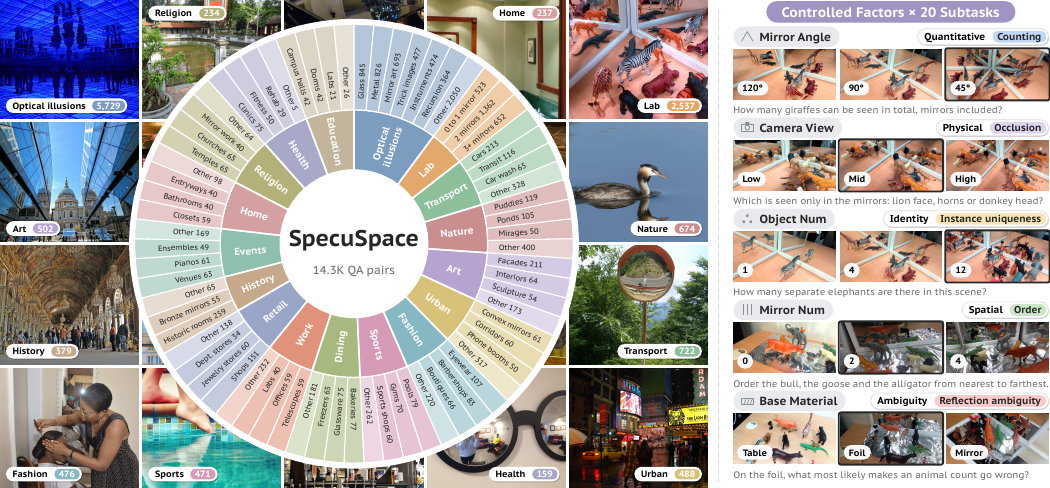}
    \vspace{-0.6em}
    \caption{\textbf{SpecuSpace covers everyday reflections and isolates each mirror factor.} \textit{Left:} questions per theme (inner ring) and scene (outer ring) over lab scenes and in-the-wild photos, with an example photo of each theme. \textit{Right:} in the lab scenes one factor changes at a time (mirror angle, camera view, number of objects, number of mirrors, base material). Each row shows one question, from one of the 20 subtasks in five dimensions, asked on the framed photo.}
    \label{fig:teaser}
  \end{center}
  \vspace{-0.8em}
}]
\begin{abstract}
Spatial reasoning in vision-language models (VLMs) assumes that every object instance in an image is a physical object. A mirror breaks this assumption, and two mirrors break it many times over. We introduce SpecuSpace, a benchmark for spatial reasoning with reflections, with 14.3K questions over 20 subtasks in five dimensions on lab RGB-D recordings and in-the-wild photos. Its core is a controlled testbed in which mirror angle, object density and viewpoint change one at a time while each object arrangement stays in place, so that the effect of the reflections can be isolated. Between two mirrors, open-weight VLMs often report twice the objects that are there. They almost always register that some objects are reflections, yet count reflections as objects, even on frames where they label each marked reflection correctly, and the over-count grows with the reflected copies regardless of model scale or reasoning. The newest proprietary models are far more accurate but still over-count as the copies multiply. Graying out both mirrors almost removes the over-count, which locates its cause in the reflected instances. GeoProbe, a suite of training-free probes that give frozen VLMs increasingly explicit geometry, tests this diagnosis beyond the controlled frames. A hint, a depth map or the reflector outline leaves the over-count in place, and only the probe that marks which instances are virtual removes it, cutting the share of answers that double the count from 62\% to 4\%.
\end{abstract}

\section{Introduction}
\label{sec:intro}

\begin{table*}[t]
\centering
\newcommand{\cmpY}{\ding{51}}
\newcommand{\cmpP}{\textcolor{black!65}{\ensuremath{\circ}}}
\newcommand{\cmpN}{}
\caption{\textbf{Comparison with related benchmarks.} \textit{Material} covers several reflector materials, \textit{Controlled factors} are varied one at a time with everything else fixed, and \textit{Mirrors} is a controlled number of mirrors, including recursive reflections. \textit{Reflection} asks about reflections, \textit{Negatives} are mirror-free look-alikes, \textit{Corresp.} links a reflection to its real source, \textit{Counterf.} asks counterfactual questions, and \textit{Abstain} asks whether the image can settle the answer. \cmpY{} indicates full support, \cmpP{} partial support.}
\label{tab:dataset_comparison}
\vspace{-1em}
\footnotesize
\setlength{\tabcolsep}{3.0pt}
\renewcommand{\arraystretch}{1.02}
\resizebox{0.92\textwidth}{!}{%
\begin{tabular}{@{}l >{\color{black!60}}c l c r l c cccc ccccc@{}}
\toprule
& \multicolumn{6}{c}{\textbf{Data}} & \multicolumn{4}{c}{\textbf{Controlled factors}} & \multicolumn{5}{c}{\textbf{Questions}} \\
\cmidrule(lr){2-7}\cmidrule(lr){8-11}\cmidrule(l){12-16}
\textbf{Benchmark} & \textbf{Year} & \textbf{Source} & \textbf{Depth} & \textbf{QAs} & \textbf{Annotation} & \textbf{Material} & \textbf{Mirrors} & \textbf{Angle} & \textbf{Density} & \textbf{Viewpoint} & \textbf{Reflection} & \textbf{Negatives} & \textbf{Corresp.} & \textbf{Counterf.} & \textbf{Abstain} \\
\midrule
HallusionBench~\cite{guan2024hallusionbench} & 2024 & Internet, edited & \cmpN & 1.1K & Manual & \cmpN & \cmpN & \cmpN & \cmpN & \cmpN & \cmpN & \cmpN & \cmpN & \cmpP & \cmpN \\
GOBench~\cite{zhu2025gobench} & 2025 & Generated & \cmpN & 5K & Manual & \cmpN & \cmpN & \cmpN & \cmpN & \cmpN & \cmpP & \cmpN & \cmpY & \cmpN & \cmpY \\
SpatiaLab~\cite{wasi2026spatialab} & 2026 & Real & \cmpN & 1.4K & Manual & \cmpN & \cmpN & \cmpN & \cmpN & \cmpN & \cmpP & \cmpN & \cmpN & \cmpN & \cmpN \\
ESI-Bench~\cite{esibench2026} & 2026 & Simulation & \cmpN & 3.1K & LLM + human & \cmpN & \cmpN & \cmpN & \cmpN & \cmpN & \cmpP & \cmpN & \cmpY & \cmpN & \cmpN \\
RoboStressBench~\cite{stressdart2026} & 2026 & Real, edited & \cmpN & 7.2K & Manual & \cmpN & \cmpN & \cmpN & \cmpN & \cmpN & \cmpP & \cmpN & \cmpN & \cmpN & \cmpN \\
PolarVQA~\cite{polarvlm2026} & 2026 & Polarimetric & \cmpN & 1K & LLM & \cmpP & \cmpN & \cmpN & \cmpN & \cmpN & \cmpY & \cmpN & \cmpN & \cmpY & \cmpN \\
MirrorBench~\cite{guo2026mirrorbench} & 2026 & Simulation & \cmpN & -- & Procedural & \cmpN & \cmpN & \cmpN & \cmpN & \cmpN & \cmpY & \cmpN & \cmpY & \cmpN & \cmpN \\
Ziliotto et al.~\cite{ziliotto2026mirror} & 2026 & Simulation & \cmpN & -- & Procedural & \cmpN & \cmpN & \cmpN & \cmpN & \cmpN & \cmpY & \cmpP & \cmpY & \cmpN & \cmpP \\
MIRA-Bench~\cite{mirabench2026} & 2026 & Real & \cmpY & 14.1K & Manual + template & \cmpY & \cmpN & \cmpN & \cmpN & \cmpP & \cmpY & \cmpN & \cmpY & \cmpN & \cmpN \\
\addlinespace[1pt]
\rowcolor{firstbg}
\textbf{SpecuSpace (Ours)} & 2026 & \textbf{Lab + in-the-wild} & \cmpY & \textbf{14.3K} & \textbf{Manual} & \cmpY & \cmpY & \cmpY & \cmpY & \cmpY & \cmpY & \cmpY & \cmpY & \cmpY & \cmpY \\
\bottomrule
\end{tabular}%
}
\end{table*}

Spatial reasoning links what a model sees to what an agent can do. A robot has to know how many objects are on a table, which one is closer, and what it would hit if it moved~\cite{introduction1, introduction2}. Many benchmarks and training recipes target these abilities in vision-language models (VLMs)~\cite{Spatial-MM, kamath2023whatsup,fu2024blink,chen2024spatialvlm,cheng2024spatialrgpt,yang2025thinking,omnispatial25}, and all of them silently assume that every object instance in the image is physical.

Mirrors, glass and polished surfaces break this assumption wherever people live. Two mirrors at an angle $\theta$ form $360^\circ/\theta - 1$ images of each object, so at $45^\circ$ most of what the camera sees is not there. A model that understands mirrors should therefore not mistake reflections for objects, and it should use what a mirror shows when the question needs it.

Recent benchmarks show that VLMs fail in reflective scenes~\cite{esibench2026,guo2026mirrorbench}, and MIRA-Bench~\cite{mirabench2026} finds that depth does not help on real RGB-D images of reflective surfaces. They measure the failure but cannot explain it, because scene, objects and reflections change together from one image to the next. It remains open whether the failure comes from not noticing the mirror or from not reasoning with it, how it grows as the reflections multiply while nothing else changes, and what information a model can act on.

To answer these questions, we introduce SpecuSpace (\cref{fig:teaser}). Its core is a controlled RGB-D testbed in which mirror angle, object density and viewpoint change one at a time while each object arrangement stays in place. The number of reflections is therefore known from geometry, and every real object in every frame is annotated. Further lab scenes and in-the-wild photos extend the benchmark to 14.3K questions over 20 subtasks in five dimensions.

The failure lies in reasoning with the mirror rather than in noticing it (\cref{fig:controlled}). Open-weight VLMs almost never miss a mirror and nearly always state that some objects are reflections, yet they count reflections as objects, even on frames where they label each marked reflection correctly. Between two mirrors, half to two thirds of their answers are exactly twice the true count. Counting accuracy drops from 77\% to 22\% at the narrowest angle, and neither model scale nor reasoning closes the gap. The newest proprietary models do much better, yet their counts still rise as the copies multiply.

Graying out the content of one mirror halves the over-count, and graying out both almost removes it, which locates the cause in the reflected instances. To test this account beyond the controlled frames, we build GeoProbe, a suite of training-free probes that give the same frozen VLMs increasingly explicit geometry, from a hint and a depth map to the reflector outline and an explicit virtual region. Only the probe that marks which instances are virtual removes the over-count, and its gain is concentrated on counting and on lab scenes, where reflections multiply.
\begin{itemize}
\item \textbf{SpecuSpace}, a benchmark of 14.3K questions for spatial reasoning with reflections, built on a controlled RGB-D testbed that changes one factor at a time.
\item \textbf{A controlled diagnosis} showing that VLMs notice mirrors but count their reflected copies as objects, more so as the copies multiply.
\item \textbf{GeoProbe}, a suite of training-free probes showing that only an explicit virtual region removes this over-count.
\end{itemize}

\section{Related Work}
\begin{figure*}[t]
  \centering
  \includegraphics[width=0.9\textwidth]{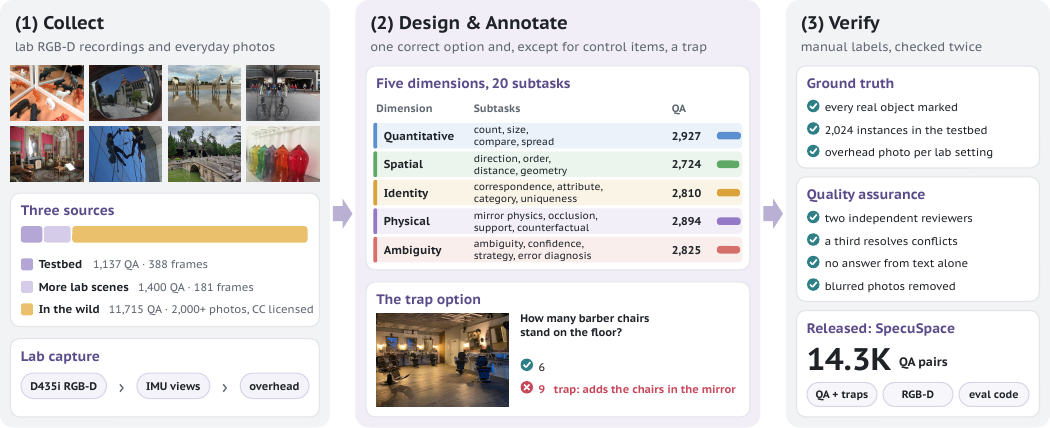}
  \caption{\textbf{Building SpecuSpace.} (1)~Lab RGB-D frames and in-the-wild photos. (2)~Each question belongs to one of 20 subtasks in five dimensions and, except for control items, has a trap option, the answer of a reader who takes the reflections at face value. (3)~Ground truth comes from manual labels, checked by two reviewers, with disagreements settled by a third.}
  \label{fig:build}
\end{figure*}

\noindent \textbf{Spatial reasoning benchmarks.}
Spatial reasoning benchmarks for VLMs~\cite{du2024embspatial,szymanska2024space3d,cheng2024spatialrgpt,Spatial-MM,song2025robospatial,liu2023visualspatialreasoning,wang2024spatialeval,li2025stibench,wang2025sitebench,zhang2025spar,wu2025spatialscore,omnispatial25,yang2025thinking,yang2025mmsi} cover position, size, orientation, metric quantities and multi-view reasoning. They all take every object instance in the image to be physical, and reflective surfaces appear at most as a small subcategory~\cite{wasi2026spatialab}. Illusion benchmarks~\cite{guan2024hallusionbench,shahgir2024illusionvqa,zhang2025illusionbench,yang2026msibench} study images that deceive perception, but a reflection is a physical optical image whose position follows from the reflector's geometry. SpecuSpace targets this case, where the image contains instances that look real, are not, and still carry valid information about the scene.

\noindent \textbf{Reflections in VLM evaluation.}
Recent benchmarks include reflections as one condition among many~\cite{esibench2026,stressdart2026,maheshwari2026catalogue}, study them through special sensors or generated images~\cite{polarvlm2026,zhu2025gobench}, or ask an agent to recognize itself in a simulated mirror~\cite{guo2026mirrorbench,ziliotto2026mirror}, where the mirror shows the agent rather than the scene. Concurrent MIRA-Bench~\cite{mirabench2026} is the closest to ours. It collects real RGB-D images of several reflective surfaces and finds that VLMs confuse real and reflected objects and that depth does not help. These benchmarks measure how often models fail, but in their images the scene, the objects and the reflections change together, so these benchmarks cannot tell whether a model misses the mirror or misreads it, or which property of the reflection drives the error. SpecuSpace differs in three ways (\cref{tab:dataset_comparison}). Its testbed changes mirror angle, object density or viewpoint one at a time while each object arrangement stays in place, so the number of reflections is known from geometry. Its instance-level annotation of every real object separates noticing a mirror from reasoning with it. Its questions add two-mirror recursions, mirror-free look-alikes, counterfactuals and questions the image cannot settle.

\noindent \textbf{Reflection-aware vision and VLM interventions.}
Vision models segment mirrors~\cite{yang2019mirror,dvmdd2025,mirrorsam2_2025}, label objects as real or reflected~\cite{wu2025rod,guo2024tro}, detect reflective regions in LiDAR~\cite{zhao2024threedref} and use mirror geometry for reconstruction~\cite{reflect3r2025} and pose estimation~\cite{mirrored}, but they do not answer questions about the real scene a reflection shows. VLM spatial abilities are usually improved by training with structural priors~\cite{posepriors,LLaVAction}, simulated data~\cite{brown2025sims-v,yang2025visualspatialtuning,wang2025spatial457}, 3D representations~\cite{wang2025vggt,wu2025spatialmllm} or reinforcement learning~\cite{liao2025R1-Zero-VSI,ouyang2025spacer,feng2025video,su2025thinking}, or at inference time with generic priors such as scene graphs~\cite{graft2026}, visual marks~\cite{yang2023setofmark} and image rectification~\cite{stressdart2026}. GeoProbe instead feeds frozen VLMs inputs specific to reflection, from a hint to an explicit virtual region derived from mirror geometry, to test which information removes the failure.

\section{The SpecuSpace Dataset}
\label{sec:data}
SpecuSpace combines a controlled RGB-D testbed, where each arrangement stays fixed while the mirrors change, with further lab scenes and in-the-wild photos (\cref{fig:build}).

\begin{figure*}[t]
  \centering
  \includegraphics[width=0.82\textwidth]{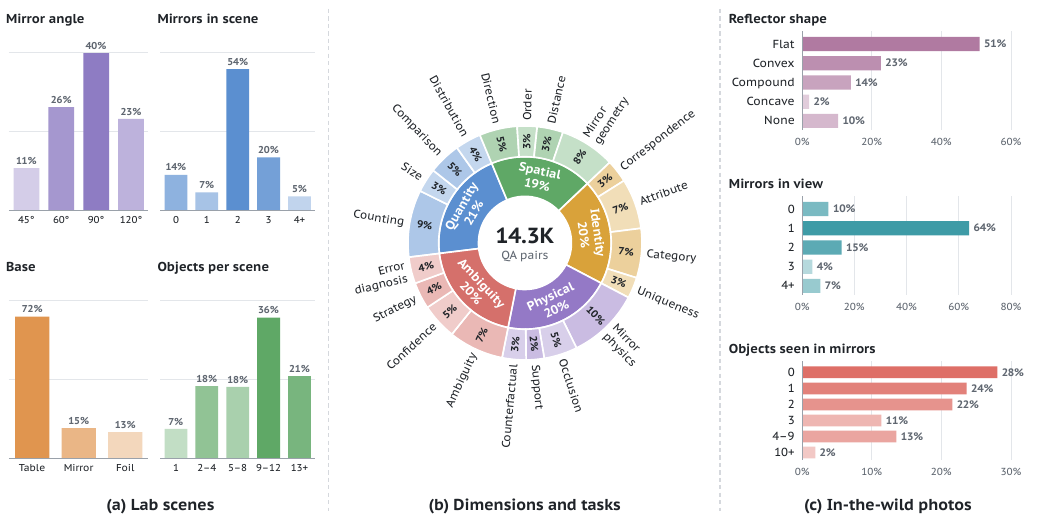}
  \caption{\textbf{Dataset statistics.} (a)~Lab questions, controlled testbed and additional lab scenes together, by mirror angle (scenes with two or more mirrors), mirrors in scene, objects per scene and base. (b)~Questions per dimension (inner ring) and subtask (outer ring) of the 14.3K questions. (c)~In-the-wild questions by reflector shape, mirrors in view and objects seen in mirrors, as shares of all in-the-wild questions.}
  \label{fig:stats}
\end{figure*}

\subsection{Data Collection}
\noindent\textbf{Controlled testbed.} Two upright white-framed mirrors stand on a plain table. The back mirror is fixed, and the left mirror turns about the shared corner to $45^\circ$, $60^\circ$, $90^\circ$ and $120^\circ$ (\cref{fig:stats}a). Three object sets (zoo animals, farm animals and similar-looking pairs) are placed inside the $45^\circ$ wedge in densities of 1, 2, 4, 8 and 12 objects. Each arrangement is filmed with the mirrors at the four angles and with both mirrors removed, without moving a single object, and each recording visits the same five camera positions, selected with the camera's IMU, which yields three to six frames per recording. This gives 75 recordings and 388 frames in which mirror angle, object density and viewpoint vary independently, and the real content of the five recordings of an arrangement is identical. Every visible real object is annotated in every frame, 2,024 in total.

\noindent\textbf{Additional lab scenes.} A further 62 recordings add configurations the testbed leaves out, such as a mirror or aluminum foil on the table as the base, boxes of three and four mirrors with recursive reflections, mirrors with thin or no frames, and paired recordings with and without mirrors in these configurations. They hold 5 to 39 objects per scene, including identical copies that test instance uniqueness. All lab data are RGB-D streams from an Intel RealSense D435i.

\noindent\textbf{In-the-wild photos.} Over 2,000 in-the-wild photos, each tagged with its number of mirrors and reflected objects, cover everyday reflectors such as mirror walls and mazes, glass doors and shop windows, facades, water, car paint, polished metal and convex road mirrors. They are retrieved through image-search APIs with theme queries, such as barbershops, mirror mazes or still water, and only photos under Creative Commons licenses that permit research reuse are kept. Mirror-free look-alikes, such as symmetric twins, test the opposite error of seeing a reflection where there is none.

\subsection{Subtasks and Statistics}
SpecuSpace contains 14.3K questions over 20 subtasks in five dimensions (\cref{fig:stats}b). Every question has four options with exactly one correct option and, except for a small set of control items, a trap option, the answer of a reader who takes the reflections at face value. \emph{Quantitative Reasoning} asks about the number and extent of the physical objects, \emph{Spatial Perception} about geometric relations and the reflectors themselves, \emph{Identity Recognition} about identities across real and virtual space, \emph{Physical Reasoning} about physical rules and counterfactuals, and \emph{Ambiguity Awareness} about what the image can and cannot settle. Every subtask is covered by lab scenes and in-the-wild photos, and the testbed adds angle series, in which one question with the same wording and options is asked on the five recordings of an arrangement.

\subsection{Annotation Pipeline}
\noindent\textbf{Ground truth.} The authors annotate every question by hand. Reflections can mislead human observers as well, so every lab setting is also photographed from overhead, a view that records the positions of all physical objects with little reflection. The annotation interface shows the RGB video, the aligned depth map and this overhead photo side by side, and every real object is marked in every frame.

\noindent\textbf{Quality assurance.} Two independent reviewers check every question and its answer, and a third resolves their disagreements. Every question is screened for wording that gives the answer away without the image: it is posed without the image to three VLMs, Qwen2.5-VL-3B, Qwen2.5-VL-7B~\cite{qwen} and Qwen3-VL-4B~\cite{qwen3vl2025}, each under four cyclic rotations of the options, and a question is rewritten if at least two of the three models answer it correctly in at least three of the four rotations. Rewritten questions are screened again. In-the-wild photos with severe noise or motion blur are removed, whereas photos whose reflections leave the answer genuinely undecidable are kept.

\section{GeoProbe: Which Geometric Input Removes the Over-Count}
\label{sec:georeflect}

\begin{figure*}[t]
  \centering
  \includegraphics[width=0.88\textwidth]{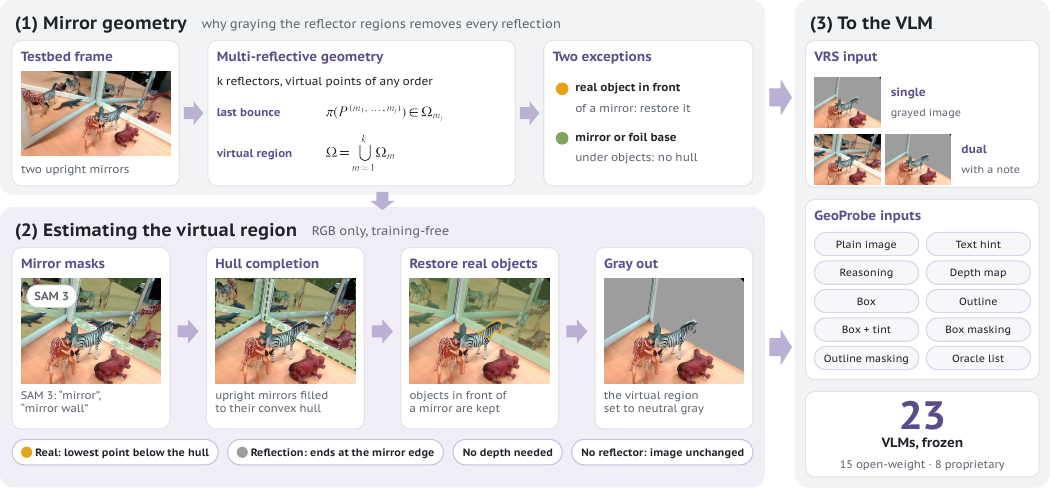}
  \caption{\textbf{GeoProbe.} (1)~Every virtual point projects into the image region of the last reflector it was seen in, so the union $\Omega$ of the reflector regions contains all reflections and differs from the virtual content only at real objects in front of a mirror and on mirror or foil bases. (2)~On a testbed frame, SAM~3~\cite{sam3_2025} masks the mirrors, each upright mirror is completed to its convex hull, real objects in front of it are restored, and the virtual region $\hat{\Omega}$ is grayed out. (3)~The edited image, alone or after the original, goes to frozen VLMs, and the other GeoProbe inputs are compared on the same models.}
  \label{fig:pipeline}
\end{figure*}

If VLMs fail because they take reflected instances for physical objects, an input that says which instances are virtual should remove the failure, whereas inputs that only describe the scene should not. GeoProbe tests this account with a suite of training-free probes that give the same frozen models increasingly explicit information about the reflections (\cref{fig:pipeline}, panel 3).

\subsection{Probe Inputs}
\label{sec:probe_inputs}
\noindent\textbf{Text.} A short hint states that the image may contain mirrors and that a reflection is not a separate object. A reasoning prompt asks the model to identify the mirrors and the reflected instances before answering. \textbf{Raw geometry.} On lab frames, the aligned depth map is given as a second image. \textbf{Marking.} The bounding box or the outline of each reflector is drawn on the image, in the spirit of Set-of-Mark prompting~\cite{yang2023setofmark}. Marking tells the model where a reflector is but leaves the interpretation of every instance to the model. \textbf{Suppression.} The content of each reflector is grayed out, either inside its bounding box, which also removes the real objects in front of it, or inside its outline, which removes everything seen in the mirror together with the real objects that overlap it. Virtual-region suppression (VRS) goes one step further and grays out only the estimated virtual region, keeping the real objects in front of each mirror (\cref{sec:gr}). Its dual-image variant gives the original image followed by the suppressed one, for questions that need the reflected content. \textbf{Upper bound.} On lab frames, an oracle note lists the real objects of the scene with their counts and states that any other instance is a reflection.

\subsection{Estimating the Virtual Region}
\label{sec:gr}
VRS estimates the virtual region from mirror geometry, without training and from the RGB image alone (\cref{fig:pipeline}, panels 1 and 2).

\noindent \textbf{Multi-reflective geometry.}
With $k$ planar reflectors $\Pi_1,\dots,\Pi_k$, a sequence of reflections $m_1,\dots,m_j$ maps a physical point $P$ to a $j$-th order virtual point $P^{(m_1,\dots,m_j)}$, and the number of such points grows quickly as reflectors are added and the angles between them narrow. Recovering every sequence from one image is ill-posed. However, every virtual point is observed along a ray whose last reflection lies on the final reflector $\Pi_{m_j}$, so it projects inside that reflector's image region,
\begin{equation}
\pi\big(P^{(m_1,\dots,m_j)}\big) \in \Omega_{m_j}, \qquad \Omega = \textstyle\bigcup_{m=1}^{k} \Omega_m,
\label{eq:virtual_region}
\end{equation}
where $\pi$ is the camera projection and $\Omega_m$ the image region of $\Pi_m$. The union $\Omega$ therefore contains every virtual instance of every order without enumerating the reflection sequences. It differs from the virtual content in two cases: a real object standing in front of a reflector, and a floor reflector such as a mirror or foil base, whose image region also contains the real objects standing on it.

\noindent \textbf{Estimating the virtual region.}
SAM~3~\cite{sam3_2025} segments reflective surfaces with the prompts ``mirror'' and ``mirror wall''. Its masks leave the objects seen in a mirror as holes, so each vertical reflector is completed to the convex hull of its mask, while floor reflectors stay uncompleted because real objects stand on them. Completion also covers the real objects in front of a mirror, and a test on the reflector's lower edge restores them without depth. A real object stands on the support surface below that edge, so part of it extends below the hull, whereas a reflection ends at the mirror's edge. On the testbed, the rule keeps 81\% of the real objects that overlap a mirror and leaves 3\% of the reflections visible. Pixels in $\hat{\Omega}$ are filled with gray, and images without a detected reflector pass unchanged, leaving mirror-free look-alikes untouched.

\begin{table*}[t]
\caption{\textbf{Accuracy (\%) of VLMs on SpecuSpace.} Overall includes the control items. The best and second-best results in each column of each block are shaded \begingroup\setlength{\fboxsep}{1.5pt}\colorbox{firstbg}{\textbf{purple}}\endgroup{} and \begingroup\setlength{\fboxsep}{1.5pt}\colorbox{secondbg}{amber}\endgroup, respectively.}
\label{bench}
\centering
\vspace{-1em}
\footnotesize
\setlength{\tabcolsep}{5pt}
\renewcommand{\arraystretch}{0.92}
\begin{tabular}{@{}lcccccccc@{}}
\toprule
& \multicolumn{5}{c}{\textbf{Dimensions}} & \multicolumn{2}{c}{\textbf{Source}} & \\
\cmidrule(lr{6pt}){2-6}\cmidrule(lr{6pt}){7-8}
\textbf{Model} & \textbf{Quantitative}$\uparrow$ & \textbf{Spatial}$\uparrow$ & \textbf{Identity}$\uparrow$ & \textbf{Physical}$\uparrow$ & \textbf{Ambiguity}$\uparrow$ & \textbf{In-the-wild}$\uparrow$ & \textbf{Lab}$\uparrow$ & \textbf{Overall}$\uparrow$ \\
\midrule
\textit{Chance} & 25.0 & 25.0 & 25.0 & 25.0 & 25.0 & 25.0 & 25.0 & 25.0 \\
\textit{Text only (mean)} & 30.6 & 30.0 & 29.6 & 31.3 & 34.7 & 30.7 & 31.7 & 31.3 \\
\midrule
\multicolumn{9}{@{}l}{\textbf{Proprietary Models}} \\
\midrule
\logo{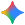}Gemini 3.8 Flash~\cite{gemini38flash} & \firstcell{76.1} & 78.7 & 85.5 & \firstcell{91.4} & \firstcell{91.4} & \firstcell{92.7} & \firstcell{80.8} & \firstcell{85.7} \\
\logo{gemini}Gemini 3.5 Flash~\cite{gemini35flash} & 63.0 & 78.7 & \firstcell{87.3} & \secondcell{87.1} & 86.2 & \secondcell{87.8} & \secondcell{78.0} & \secondcell{82.0} \\
\logo{gemini}Gemini 3.5 Flash-Lite~\cite{gemini} & 34.8 & 59.0 & 63.6 & 50.0 & 53.4 & 65.0 & 46.9 & 54.3 \\
\thinhline
\logo{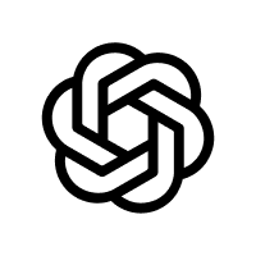}GPT-6.1 Sol~\cite{openai_models} & 63.0 & \firstcell{80.3} & \firstcell{87.3} & 78.6 & \firstcell{91.4} & 86.2 & \secondcell{78.0} & 81.3 \\
\logo{openai}GPT-6.1 Terra~\cite{openai_models} & \secondcell{71.7} & \firstcell{80.3} & 85.5 & 74.3 & 87.9 & 87.0 & 76.3 & 80.7 \\
\logo{openai}GPT-6 Luna~\cite{openai_models} & 28.3 & 42.6 & 54.5 & 50.0 & 58.6 & 57.7 & 42.4 & 48.7 \\
\logo{openai}GPT-5.6 Luna~\cite{openai2026gpt56} & 28.3 & 50.8 & 50.9 & 45.7 & 60.3 & 56.9 & 43.5 & 49.0 \\
\logo{openai}GPT-5.4~\cite{openai_models} & 26.1 & 54.1 & 70.9 & 55.7 & 70.7 & 68.3 & 49.7 & 57.3 \\
\midrule
\multicolumn{9}{@{}l}{\textbf{Open-weight Models}} \\
\midrule
\logo{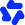}Qwen2.5-VL-3B~\cite{qwen} & 30.6 & 34.2 & 46.2 & 35.7 & 35.9 & 39.3 & 37.6 & 38.3 \\
\logo{qwen}Qwen2.5-VL-7B~\cite{qwen} & 31.8 & 33.9 & 43.4 & 37.5 & 42.4 & 45.0 & 35.7 & 39.5 \\
\logo{qwen}Qwen2.5-VL-32B~\cite{qwen} & 39.2 & 43.9 & 52.6 & 47.6 & 57.9 & 55.3 & 46.0 & 49.8 \\
\logo{qwen}Qwen2.5-VL-72B~\cite{qwen} & 43.9 & 47.6 & \secondcell{60.0} & \secondcell{54.3} & 62.6 & 61.3 & \secondcell{51.0} & 55.2 \\
\thinhline
\logo{qwen}Qwen3-VL-4B~\cite{qwen3vl2025} & 42.0 & 39.6 & 48.3 & 43.9 & 51.0 & 54.1 & 41.1 & 46.4 \\
\logo{qwen}Qwen3-VL-8B~\cite{qwen3vl2025} & \firstcell{48.6} & 40.5 & 55.7 & 48.4 & 53.7 & 55.2 & 47.3 & 50.6 \\
\logo{qwen}Qwen3-VL-32B~\cite{qwen3vl2025} & 41.2 & 50.4 & 57.2 & 53.1 & 61.1 & \secondcell{62.6} & 48.7 & 54.4 \\
\thinhline
\logo{qwen}Qwen3.5-9B~\cite{qwen35_2026} & 43.5 & 45.9 & 48.9 & 48.1 & 60.2 & 57.3 & 46.2 & 50.7 \\
\logo{qwen}Qwen3.8-27B~\cite{qwen38_2026} & \secondcell{46.7} & \secondcell{51.6} & 56.0 & 50.6 & \secondcell{69.7} & 61.6 & \firstcell{52.6} & \secondcell{56.3} \\
\thinhline
\logo{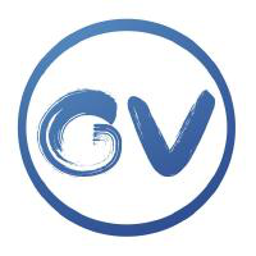}InternVL3.5-8B~\cite{internvl35_2025} & 38.0 & 38.7 & 49.8 & 35.7 & 48.1 & 50.8 & 38.5 & 43.5 \\
\logo{internvl}InternVL3.5-38B~\cite{internvl35_2025} & 36.5 & 42.2 & \firstcell{61.2} & 47.9 & 62.9 & 58.2 & 47.4 & 51.8 \\
\thinhline
\logo{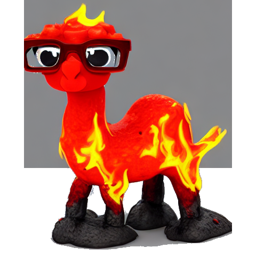}LLaVA-OneVision-7B~\cite{llavaonevision2024} & 34.5 & 30.2 & 43.1 & 33.7 & 40.7 & 43.7 & 34.1 & 38.0 \\
\thinhline
\logo{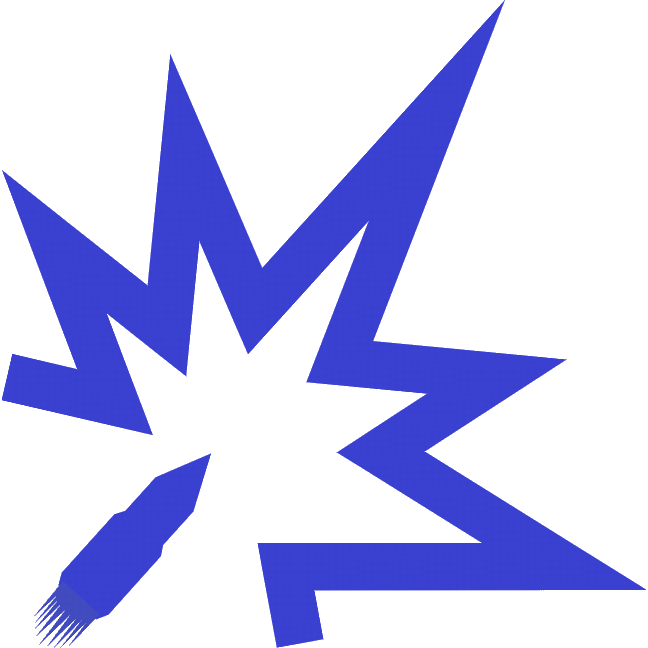}MiniCPM-V 4.6~\cite{minicpm} & 35.3 & 38.7 & 46.5 & 38.5 & 41.5 & 43.7 & 40.1 & 41.5 \\
\thinhline
\logo{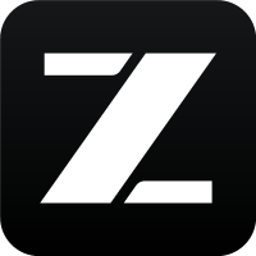}GLM-4.6V-Flash~\cite{glm4v2025} & 40.4 & 41.3 & 50.8 & 43.9 & 52.5 & 53.2 & 43.2 & 47.3 \\
\thinhline
\logo{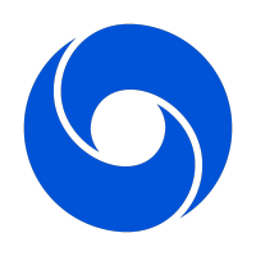}Gemma 4 31B~\cite{gemma4_2026} & 37.3 & \firstcell{56.7} & 55.4 & \firstcell{55.1} & \firstcell{72.1} & \firstcell{68.1} & 49.9 & \firstcell{57.4} \\
\midrule
\textit{\textbf{Mean (open-weight)}} & 39.3 & 42.4 & 51.7 & 44.9 & 54.2 & 53.9 & 44.0 & 48.0 \\
\bottomrule
\end{tabular}
\vspace{-0.5em}
\end{table*}

\section{Experiments}
\label{sec:experiments}

\subsection{Experimental Setup}
\label{sec:setup}
\noindent\textbf{Evaluation data.} Lab scenes and in-the-wild photos are split by scene into a development and a test split. All probe settings are fixed on the development split, and all lab and in-the-wild results are on the test split. The controlled testbed (388 frames) is evaluated as a whole. It has questions of the 20 subtasks and instance questions, balanced between real objects and reflections, that ask whether one outlined object is real. Every frame also carries three fixed questions on the number of mirrors, whether some objects are reflections and the number of objects on the table.

\noindent\textbf{Models.} We evaluate 15 open-weight VLMs from six families, 3B to 72B parameters, including several sizes and generations of the Qwen VL series. We also evaluate eight proprietary models, five GPT models~\cite{openai_models,openai2026gpt56} and three Gemini models~\cite{gemini38flash,gemini35flash,gemini}. The testbed analyses, the probe comparisons and the qualitative counts use the ten open-weight models of the LLaVA-OneVision~\cite{llavaonevision2024}, Qwen2.5-VL~\cite{qwen}, Qwen3-VL~\cite{qwen3vl2025} and InternVL3.5~\cite{internvl35_2025} series. The depth map and the oracle are available for lab scenes only.

\noindent\textbf{Metrics.} Besides accuracy, we report the \emph{trap rate}, the fraction of answers that pick the trap option.

\subsection{Noticing Is Not the Bottleneck}
\label{sec:findings}

\begin{figure*}[t]
  \centering
  \includegraphics[width=0.88\textwidth]{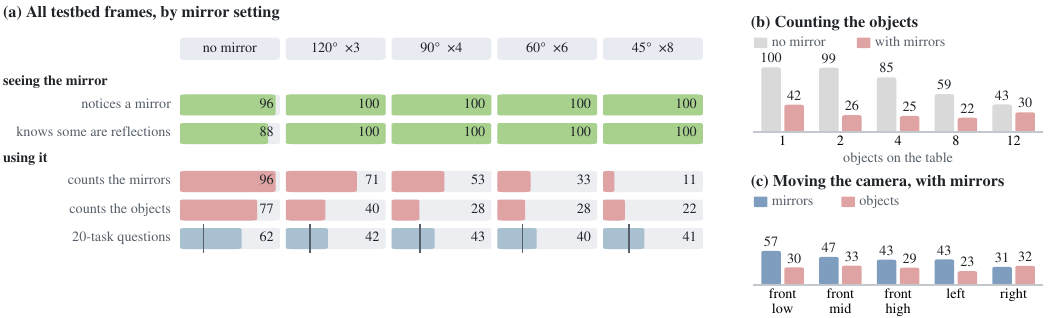}
  \caption{\textbf{Recognition stays high while counting falls} (testbed, mean over models). (a)~Accuracy by mirror setting ($\times k$: times each object is seen), with ticks marking accuracy without the image. (b)~The mirror hurts counting most where it is otherwise easy. (c)~With mirrors, counting accuracy stays low at every camera position.}
  \label{fig:controlled}
\end{figure*}

\begin{figure*}[t]
  \centering
  \includegraphics[width=0.85\textwidth]{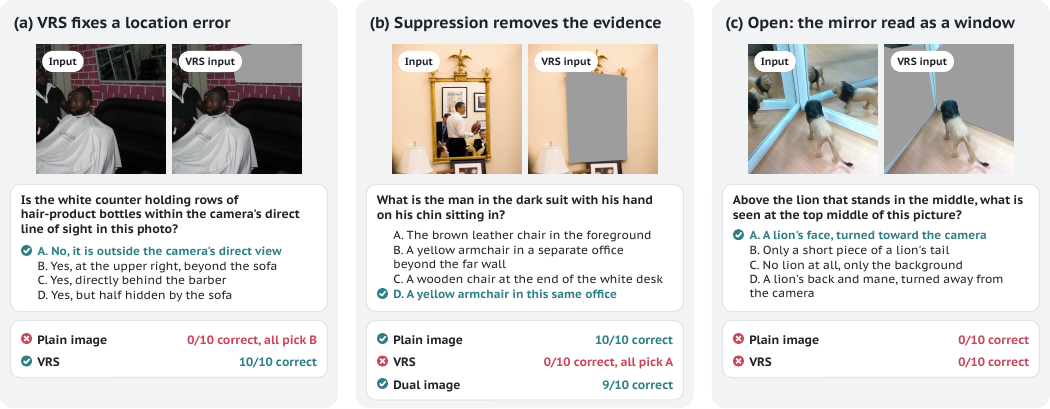}
  \caption{\textbf{Qualitative examples} (check mark: correct option, counts: number of models answering correctly). (a)~A counter is seen only in the mirror, and every model places it beyond the sofa. VRS corrects every model's answer. (b)~Suppression removes the reflection the question asks about, and the dual-image variant recovers it. (c)~The mirrors above the lion show its face, yet models report its back, as through a window, or no lion.}
  \label{fig:qual}
\end{figure*}

\noindent\textbf{Main results.} \Cref{bench} reports accuracy on SpecuSpace. The open-weight models average 48.0\%, against 31.3\% without the image and 25\% by chance, and the best of them, Gemma 4 31B~\cite{gemma4_2026}, reaches 57.4\%. Quantitative Reasoning is the hardest dimension, at 39.3\% on average, and lab scenes, where reflections multiply, are harder than in-the-wild photos, 44.0\% against 53.9\%.

\begin{table*}[t]
\caption{\textbf{Which input removes the over-count.} Accuracy (\%) with the plain image, then change in points. Best and second best, oracle excluded, are shaded \begingroup\setlength{\fboxsep}{1.5pt}\colorbox{firstbg}{\textbf{purple}}\endgroup{} and \begingroup\setlength{\fboxsep}{1.5pt}\colorbox{secondbg}{amber}\endgroup.}
\label{ablation}
\centering
\vspace{-1em}
\footnotesize
\setlength{\tabcolsep}{4.5pt}
\renewcommand{\arraystretch}{0.92}
\begin{tabular}{@{}lcccccccc@{}}
\toprule
& \multicolumn{5}{c}{\textbf{Dimensions}} & \multicolumn{2}{c}{\textbf{Source}} & \\
\cmidrule(lr{4pt}){2-6}\cmidrule(lr{4pt}){7-8}
\textbf{Input} & \textbf{Quantitative}$\uparrow$ & \textbf{Spatial}$\uparrow$ & \textbf{Identity}$\uparrow$ & \textbf{Physical}$\uparrow$ & \textbf{Ambiguity}$\uparrow$ & \textbf{In-the-wild}$\uparrow$ & \textbf{Lab}$\uparrow$ & \textbf{Overall}$\uparrow$ \\
\midrule
Plain RGB image (accuracy, \%) & 38.6 & 40.1 & 51.8 & 43.8 & 51.6 & 52.5 & 42.7 & 46.7 \\
\midrule
Text only (no image) & $-5.6$ & $-8.9$ & $-20.6$ & $-10.4$ & $-17.4$ & $-21.1$ & $-9.3$ & $-14.1$ \\
\midrule
\multicolumn{9}{@{}l}{\textit{Text}} \\
Hint (``the image may contain mirrors'') & $+3.3$ & $+0.2$ & $+5.3$ & $+1.9$ & \secondcell{$+4.4$} & \firstcell{$+3.6$} & $+2.2$ & $+2.8$ \\
Reason before answering & $+4.3$ & $-2.5$ & $+0.1$ & \secondcell{$+2.0$} & $-2.1$ & $+0.4$ & $-0.0$ & $+0.1$ \\
\thinhline
\multicolumn{9}{@{}l}{\textit{Raw geometry}} \\
Aligned depth map & $+0.7$ & $-0.8$ & $+1.5$ & $+0.9$ & $+2.2$ & -- & $+0.8$ & -- \\
\thinhline
\multicolumn{9}{@{}l}{\textit{Marking}} \\
Reflector bounding box & $+4.0$ & \secondcell{$+2.0$} & \firstcell{$+5.7$} & \secondcell{$+2.0$} & \secondcell{$+4.4$} & $+3.2$ & $+3.4$ & \secondcell{$+3.3$} \\
Reflector outline & $+4.2$ & $+1.7$ & \secondcell{$+5.4$} & \firstcell{$+2.3$} & \firstcell{$+5.0$} & \secondcell{$+3.4$} & \secondcell{$+3.6$} & \firstcell{$+3.5$} \\
\thinhline
\multicolumn{9}{@{}l}{\textit{Suppression}} \\
Bounding-box masking & $+7.0$ & $-3.4$ & $-2.3$ & $-3.9$ & $-7.0$ & $-6.3$ & $-0.5$ & $-2.9$ \\
Outline masking (no restoration) & \firstcell{$+10.7$} & $+1.6$ & $+2.2$ & $-2.1$ & $-1.9$ & $-2.3$ & \firstcell{$+3.8$} & $+1.3$ \\
\textbf{VRS} & \secondcell{$+10.6$} & $+1.6$ & $+5.0$ & $-1.6$ & $-0.1$ & $+0.5$ & \secondcell{$+3.6$} & $+2.4$ \\
\textbf{VRS, dual image} & $+5.1$ & \firstcell{$+2.2$} & $+3.0$ & $+0.7$ & $+3.6$ & $+1.6$ & $+3.4$ & $+2.7$ \\
\midrule
\multicolumn{9}{@{}l}{\textit{Upper bound}} \\
Oracle list of real objects & $+13.7$ & $+1.5$ & $+7.4$ & $+3.0$ & $+5.6$ & -- & $+5.9$ & -- \\
\bottomrule
\end{tabular}
\end{table*}

\noindent\textbf{Do the models notice the mirror?}
No model answers ``no mirror'' on a testbed frame that contains one, and 3,139 of 3,140 answers on mirrored frames state that some objects are reflections (\cref{fig:controlled}a). Telling which instance is real is harder. Asked whether one outlined object is real or a reflection, the models recognize 87\% of the reflections but only 58\% of the real objects. Recognition of real objects falls from 66\% at $120^\circ$ to 44\% at $45^\circ$, in line with the instance-level errors reported by MIRA-Bench~\cite{mirabench2026}.
\finding{1}{Open-weight VLMs notice mirrors and reflections, but often take real objects for reflections.}

\noindent\textbf{Can they use what the mirror shows?}
Once the answer depends on the mirror, accuracy collapses although the objects never move. The mirror count is right on 71\% of the frames at $120^\circ$ and on 11\% at $45^\circ$, where 89\% of the answers are ``three or more'' because a mirror seen in the other mirror is counted as another mirror. Accuracy on the number of objects on the table falls from 77\% without a mirror to 22\% at $45^\circ$, and with the four options, half to two thirds of the answers at every angle are exactly twice the true count. Without options, 78\% of the counts on mirrored frames exceed the truth, against 7\% without a mirror, and the mean error grows from $+1.7$ objects at $120^\circ$ to $+4.6$ at $45^\circ$. The drop is largest where counting is otherwise trivial (\cref{fig:controlled}b), does not depend on the viewpoint (\cref{fig:controlled}c), and holds for the angle-series questions of the 20 subtasks, on which accuracy falls from 61.7\% without a mirror to 39.6 to 43.2\% with mirrors.
The over-count does not follow the models' own instance judgments. On mirrored frames where a model labels every outlined reflection as a reflection, 80\% of its counts still exceed the truth. An object visible only in a mirror is misplaced as well, and every model puts the counter in \cref{fig:qual}a beyond the sofa.
\finding{2}{Open-weight VLMs count reflected copies as objects even when labeling them correctly, more so as copies multiply.}

\noindent\textbf{Where does the over-count come from?}
On the testbed we gray out the content of one mirror, of both, or only the higher-order images formed by more than one reflection, and ask how many objects physically stand on the table, which no mask can change. The share of counts above the truth falls from 64\% to 31\% with either mirror grayed out and to 4\% with both, and accuracy rises from 30\% to 66\% with both grayed out. At $45^\circ$, where most copies are images of images, graying out only the higher-order images lifts Qwen3-VL-32B from 28\% to 71\%, against 47\% for a whole mirror, whereas at $120^\circ$ it helps less. The error follows the number of reflected copies rather than the mirror itself.
\finding{3}{Graying out one mirror halves the over-count, and graying out both almost removes it.}

\noindent\textbf{Do they follow priors instead of the image?}
Grouping the trap options by the belief about mirrors they encode~\cite{vo2025vlmsbiased} reveals three priors that are stable across models. The first is the doubled count. The second, a single bounce, reads the image of one mirror in the other as a further mirror. The third, content where it appears, places a reflected object behind the mirror. The last is the most frequent trap on questions about where a reflected object is, with 57\% of the errors, and is chosen as often without the image as with it. Mirrors lying on the table raise the trap rate of lab questions from 25\% with upright mirrors to 31\%. Larger models do not avoid these traps. The share of the doubled count rises from 19\% to 68\% between Qwen3-VL-8B and 32B, and from 74\% to 91\% between Qwen2.5-VL-32B and 72B.
\finding{4}{Open-weight VLMs follow three priors about mirrors, and larger models still choose them.}

\noindent\textbf{Do scale or reasoning help?}
From Qwen2.5-VL-3B to 72B, accuracy rises from 39.3\% to 61.3\% on in-the-wild photos but only from 37.6\% to 51.0\% on lab scenes. Reasoning before answering changes the average by $+0.1$ points. It helps Quantitative Reasoning by 4.3 points but costs 2.5 on Spatial Perception and 2.1 on Ambiguity Awareness, where the models more often commit to an answer the image cannot settle.
\finding{5}{For open-weight VLMs, neither scale nor reasoning corrects the misreading of reflections.}

\noindent\textbf{Do the newest proprietary models do better?}
They are far more accurate. Gemini 3.8 Flash and GPT-6.1 Sol~\cite{openai_models} reach 85.7\% and 81.3\% (\cref{bench}). On the testbed, GPT-6.1 Terra~\cite{openai_models} and Gemini 3.8 Flash count the mirrors correctly at every angle (95 to 100\%), and Gemini 3.8 Flash judges 99.7\% of the outlined real objects correctly. Their accuracy on the number of objects on the table still falls once mirrors are added, from 92\% to 72\% at $45^\circ$ for GPT-6.1 Terra and from 97\% to 82 to 90\% for Gemini 3.8 Flash, and about 90\% of their wrong counts are too high.
\finding{6}{The newest proprietary models perform far better and read mirror geometry, yet still over-count as copies multiply.}

\subsection{What the Probes Show}
\label{sec:grresults}
Only VRS removes the over-count. On the mirrored testbed frames, the share of doubled counts falls from 62\% to 4\% with VRS, against 57\% with the hint, 48\% with the depth map and 49\% with the outline. On the test split, VRS raises accuracy by $+2.4$ points, with the largest gain on lab scenes ($+3.6$), where reflections multiply. On in-the-wild photos, whose reflectors are often glass or water, the dual image, which keeps the content seen through them, adds $+1.6$.

\subsection{From a Hint to an Explicit Virtual Region}
\label{sec:ablation}\label{sec:probes}
\noindent \textbf{Raw geometry and marking help little.} The aligned depth map adds only $+0.8$ points, since depth inside a mirror measures the reflected content, and marking reflector boxes or outlines~\cite{yang2023setofmark} adds less than a point over the hint.

\noindent \textbf{Explicit virtual regions help where reflections multiply.} Suppression gives the largest gains on Quantitative Reasoning, $+10.6$ for VRS, and on the counting-type questions of dense lab scenes, $+19.2$ and $+10.9$ with two and three or more reflectors against $+7.3$ with one. VRS with box marking and hint gives $+4.0$ overall.

\noindent \textbf{Headroom.} On lab questions, an oracle list of the real objects raises accuracy by only $+5.9$ points, against $+3.6$ for VRS. Quantitative Reasoning and Identity Recognition improve by 13.7 and 7.4 points, whereas Spatial Perception and Physical Reasoning barely move, by 1.5 and 3.0, because these questions need what the mirror shows.
\finding{7}{Even when told which objects are real, open-weight VLMs reach only 49\% on lab questions, so knowing what is real improves counting but not reasoning with what the mirror shows.}

\section{Conclusion}

Open-weight VLMs notice the mirror but count its reflections as objects, and even the newest proprietary models over-count. Among GeoProbe inputs, only an explicit virtual region removes this over-count. Future models should separate real from virtual instances.

{
    \small
    \bibliographystyle{ieeenat_fullname}
    \bibliography{main}
}

\end{document}